\documentclass[conference]{IEEEtran}
\IEEEoverridecommandlockouts
\usepackage{cite}
\usepackage{amsmath,amssymb,amsfonts}
\usepackage{graphicx}
\graphicspath{{figures/}}
\usepackage{textcomp}
\usepackage{xcolor}
\usepackage{booktabs}
\usepackage[hidelinks]{hyperref}
\def\BibTeX{{\rm B\kern-.05em{\sc i\kern-.025em b}\kern-.08em T\kern-.1667em\lower.7ex\hbox{E}\kern-.125emX}}

\begin{document}

\title{Knowing When You Do Not Know:\\
Sequential Map-Anchored Visual Localization\\
for GNSS-Denied UAV Flight}

\author{\IEEEauthorblockN{Yusuf G\"unel}
\IEEEauthorblockA{\textit{Independent Researcher} \\
Ankara, T\"urkiye \\
yusufgunel71@hotmail.com}}

\maketitle

\begin{abstract}
Matching a downward-looking camera against a pre-loaded satellite map is the
standard route to absolute position when GNSS is denied. The recent literature
optimises this as a single-image retrieval problem, and the common benchmark
is close to saturated. A flying aircraft, however, produces a \emph{sequence},
and in that setting the larger problem is that many frames cannot be matched
at all. We fuse
cross-view matching with visual odometry in a particle filter and evaluate on
ten real UAV survey flights spanning 406--2572\,m altitude, 9--103\,km per
flight and acquisition dates from 2016 to 2023. On the seven flights whose
imagery is usable against the basemap the system holds a median error of
8.4--24.8\,m with $\geq$99.7\% of frames localised, while visual odometry
alone drifts 2803\,m over 74\,km. The same machinery gives two further
results. The residual rotation of each map match exposes the platform's
heading error, so the system can calibrate its own magnetometer deviation
without GNSS, cutting odometry drift from 3.795\% to 0.865\% of distance
travelled. The \emph{match rate}, which can be measured on a planned route
before flight, predicts whether the system will work there at all
($\rho=-0.764$ against log error, with a threshold near 50\%). We also report
a negative result. Replacing LoFTR with RoMa raises the match rate on the
failing flights from 12--42\% to 96--100\%, yet makes end-to-end accuracy much
\emph{worse}, because RoMa returns confident correspondences for unrelated
imagery. In localization, a matcher earns its place by returning nothing when
the imagery does not match.
\end{abstract}


\section{Introduction}

An unmanned aerial vehicle whose GNSS receiver is jammed or spoofed loses
absolute position. Inertial and visual odometry continue to supply relative
motion, but their error accumulates without bound: on the 74\,km flight
studied here, frame-to-frame visual odometry ends 2803\,m from truth. The
established remedy is to carry a georeferenced satellite basemap and recover
absolute position by matching what the camera sees against it.

Recent work treats this as cross-view image retrieval and has driven the
common benchmark close to saturation; University-1652 now sits at 97.5\%
Recall@1~\cite{mgs2net}. That framing assumes the hard part is choosing
correctly among candidate locations. Over real terrain we find that a
different constraint dominates. On a substantial fraction of frames \emph{no}
correct match exists to be chosen. Over water, uniform farmland, or
repeated building patterns, and wherever the basemap and the camera disagree
in season or in years, matching returns nothing usable. In our single-frame
baseline this is 23\% of frames on the easiest flight in our set and 96\% on
the hardest.

The frames of a flight are not independent photographs. They lie along a
trajectory, and frames that cannot be matched are bracketed by frames that
can. We therefore treat the problem as sequential state estimation: visual
odometry supplies a motion model, map matching supplies absolute fixes and is
permitted to fail, and a particle filter carries the two together. This is
standard practice in ground robotics and has only recently appeared for UAVs
with learned matchers (Section~\ref{sec:related}), so we do not claim the
fusion itself. We add an evaluation on a public benchmark across a wide
altitude range, started without a position prior and including the flights on
which the method fails, and three findings that come out of it.

Our contributions are:

\begin{enumerate}
\item A sequential map-anchored localization system evaluated on \emph{ten}
real UAV flights rather than one, spanning a 6.3$\times$ altitude range and
seven years of acquisition dates, fully automatic with per-flight calibration
derived from each flight's own first 20\% and evaluated on the remainder
(Section~\ref{sec:results}).
\item Online self-calibration of platform heading and image scale from the
geometry of the map matches themselves, requiring no GNSS. The measured
magnetometer deviation, $-1.93^\circ$ and $-7.08^\circ$ on the two legs of a
survey pattern, agrees with the GNSS-derived value in magnitude and sign, and
correcting for it reduces odometry drift by a factor of 4.4
(Section~\ref{sec:selfcal}).
\item A pre-flight predictor of deployability. The fraction of frames that
match the basemap at a known position separates working from failing flights
with $\rho = -0.764$ against log error and a threshold near 50\%. Because it
requires no flight, ``will this work here?'' can be answered before take-off
(Section~\ref{sec:law}). The same predictor transfers to a thermal sensor at
night, where a structure score read off the basemap alone separates
localisable frames from the rest at $\mathrm{AUC}=0.852$
(Section~\ref{sec:night}).
\item A negative result on matcher choice, with its cause measured. A
stronger dense matcher degrades localization because it does not refuse to
match unrelated imagery (Section~\ref{sec:matcher}).
\end{enumerate}

\section{Related Work}
\label{sec:related}

\textbf{Cross-view geo-localization.} The dominant formulation matches a
single UAV image against a database of satellite tiles. Recent entries include
transformer and state-space architectures~\cite{dinogfsa,mgs2net}, robustness
to off-nadir viewing~\cite{offnadir}, degraded imagery~\cite{relate}, and
metric scale recovery via semantic anchors~\cite{scaleaware}. Surveying
twenty such papers from 2024--2026 we found none that fuse the per-frame
result with a motion model over time.

\textbf{Sequential localization against overhead imagery.} Particle filtering
against aerial maps is established for \emph{ground} platforms: BEV-Patch-PF
combines learned bird's-eye matching with a particle filter for off-road
vehicles~\cite{bevpatchpf}, and earlier work localises street-level imagery
city-wide to roughly 20\,m~\cite{downes}. For aircraft, Shan et
al.~\cite{shan} filter optical flow against map correlation. Since 2025 the
same structure has appeared with learned components. SWA-PF~\cite{swapf}
weights particles by semantic agreement between the UAV view and a semantic
map, and CPFL~\cite{cpfl} propagates particles with inter-frame homographies
and weights them with a learned cross-view network; both evaluate on the MAFS
campus flights at 150--500\,m and report mean or median errors near 5--7\,m.
Li et al.~\cite{gimpf} fuse feature-based visual odometry with a zero-shot
dense matcher (GIM\_DKM) in a particle filter and report a mean error of
5.02\,m over twelve trajectories, nine real and three synthetic, with the
initial position of each trajectory assumed known. TRACE-Loc~\cite{traceloc}
applies motion-consistent path selection to cross-view retrieval on
UAV-VisLoc, for initial localization at a coarser scale (median 93.75\,m).

Sequential fusion on an aircraft is therefore established, and our headline
errors are higher than those above. They are not directly comparable: we
evaluate on a public benchmark at 406--2572\,m rather than on a private
collection at a few hundred metres, start each flight without a position
prior, and keep the three flights on which the method fails in the reported
results. What this setting adds is the material in Sections~\ref{sec:selfcal},
\ref{sec:law} and~\ref{sec:matcher}: self-calibration from match geometry, a
pre-flight predictor of where the method works, and a matcher that degrades
localization by matching too readily.

\textbf{Image matching.} LoFTR~\cite{loftr} performs detector-free coarse-to-fine
matching with transformers. RoMa~\cite{roma} predicts a dense warp with a
foundation-model encoder and leads current matching benchmarks. We use both
and report in Section~\ref{sec:matcher} why benchmark ranking does not transfer
to this task.

\section{Method}

\subsection{Frame preparation}
Each UAV frame is rotated to north-up using the platform heading and resampled
to the basemap's ground scale, giving a metric, north-aligned crop covering
$300 \times 300$\,m. Heading comes from the inertial unit and altitude from the
barometric altimeter; neither depends on GNSS, matching the pose-prior protocol
used by contemporary benchmarks. The basemap is stored in EPSG:4326, whose
pixels are square in degrees but not in metres (at our latitude
0.2526\,m/px east-west against 0.2974\,m/px north-south, a 17.8\% anisotropy),
so satellite crops are resampled to be metrically square before matching.

\subsection{Absolute fixes}
A grid of overlapping 300\,m basemap tiles is indexed with frozen DINOv2
descriptors~\cite{dinov2}. For a query frame, the nearest tiles by cosine
similarity give candidate regions; each candidate is verified by LoFTR matching
against a 400\,m crop, followed by MAGSAC homography estimation. The image
centre transported through the homography gives a ground point.

\subsection{From image centre to aircraft position}
\label{sec:boresight}
The matched ground point is where the optical axis meets the ground, not where
the aircraft is. With altitude $h$ and attitude angle $\theta$ the two differ
by $h\tan\theta$; at 466\,m a $2^\circ$ tilt displaces the estimate by 16\,m.
Regressing localization error in the body frame against attitude recovers this
relation with coefficients $+0.981$ (along-track) and $-0.972$ (cross-track),
confirming the model. Calibrating the constant mounting offset on a flight's
first 20\% and evaluating on the remaining 80\% reduces median error from
16.82\,m to 6.12\,m.

Two safeguards proved necessary across flights. First, the recorded height is
not always true height above ground; on one flight (recorded 2313\,m) applying
the correction \emph{increased} error from 27.8\,m to 131.2\,m, so an effective
altitude is estimated from the data. Second, calibration frames are split in
half, the correction is fitted on one half and verified on the other, and a
correction that does not reduce error is not applied. This declined to fire on
two of nine flights.

\subsection{Sequential fusion}
State is planar position. The motion model applies the odometry increment with
process noise matched to its measured step accuracy. The measurement model
treats candidate positions as a multi-modal likelihood with a flat outlier
floor. A Kalman filter is inappropriate here: map matching is usually accurate
to metres but occasionally confident and completely wrong, giving a
heavy-tailed, multi-modal error distribution that a single Gaussian mode cannot
represent.

Two mechanisms proved essential in practice. \emph{Measurement-driven
injection}: once the particle cloud contracts to a few metres, no particle lies
near a fix 100\,m away, the likelihood is uniformly zero and the filter cannot
move even when the measurement is correct. We observed a filter stay locked
105\,m from truth for twenty frames while receiving 4--10\,m measurements.
Replacing a fraction of particles with draws from the measurement distribution
each step resolves this. \emph{Dead reckoning on the heading}: when odometry
fails, propagating the last motion \emph{vector} fails at turns; propagating
speed along the inertially-known heading does not.

Because the predicted position is known, verification normally requires a
single match attempt rather than a search over the map: 1.52 calls per frame
against 3.80 for the single-frame baseline.

\subsection{Self-calibration from the map}
\label{sec:selfcal}
The homography aligning a north-up frame to a north-up tile carries a residual
rotation. If heading were exact this residual would be zero; it is therefore a
direct measurement of heading error. Measured across a survey flight it was
$-1.93^\circ$ ($\sigma=0.86$) on the northwest legs and $-7.08^\circ$
($\sigma=1.73$) on the southeast legs. Heading error varying with heading is
the signature of magnetometer hard-iron distortion. The GNSS-derived odometry
direction bias on the same legs was $+1.65^\circ$ and $+7.22^\circ$: same
magnitudes, opposite sign, as the geometry predicts. Feeding a running estimate
of this residual back into the odometry reduced drift from 3.795\% to 0.865\%
of distance travelled, that is 2803\,m to 639\,m over 74\,km, using no
positioning information of any kind. The scale component of the same homography
similarly corrects the assumed ground sampling distance as terrain elevation
changes.

\section{Experimental Setup}

\begin{figure*}[t]
\centering
\includegraphics[width=\textwidth]{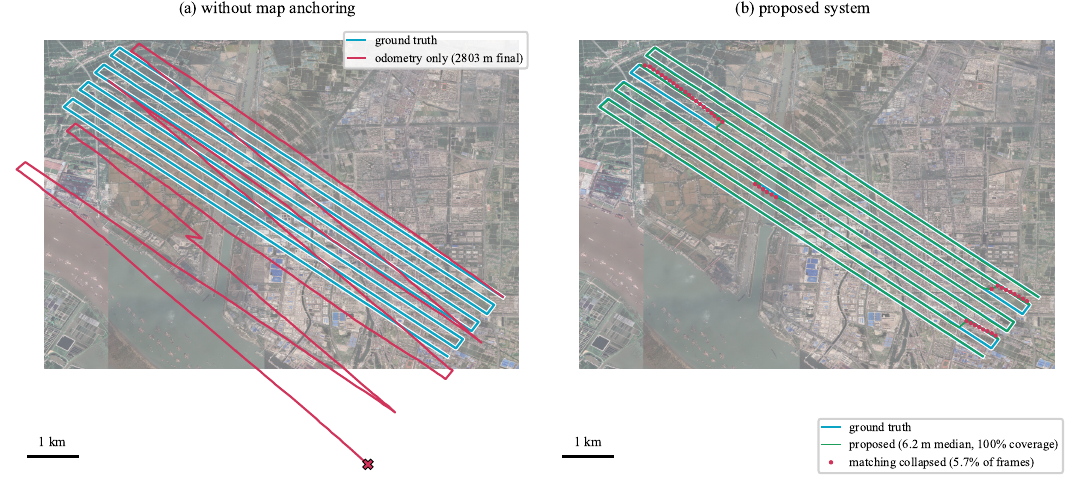}
\caption{Flight 03 (768 frames, 74\,km, 466\,m AGL) over its
8.8$\times$7.3\,km orthophoto. Both panels share one frame of reference.
(a) Visual odometry alone accumulates heading and scale error until it leaves
the basemap entirely, ending 2803\,m from truth ($\times$). (b) The same
odometry anchored by map matches stays on the true track for every frame; the
marked frames are the four segments where matching collapses and the filter
coasts on the motion model alone until it re-anchors.}
\label{fig:trajectory}
\end{figure*}

\begin{figure}[t]
\centering
\includegraphics[width=\columnwidth]{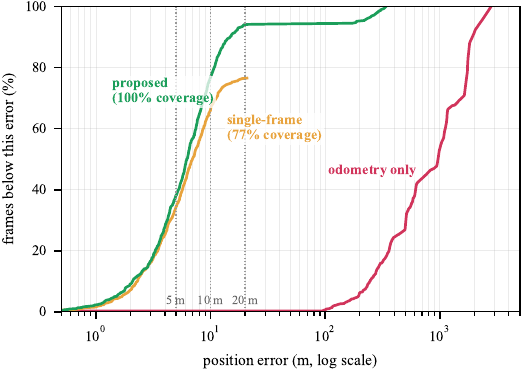}
\caption{Error distribution on flight 03. The denominator is every frame of
the flight, not every frame a method chose to answer, so a curve that stops
short is a method that declined: single-frame matching ends at 77\% because
it produces nothing on the rest. Fusion converts that shortfall into coverage
without giving up the accuracy of the frames matching does solve.}
\label{fig:cdf}
\end{figure}

We use UAV-VisLoc~\cite{uavvisloc}, which pairs real survey flights with
georeferenced basemaps and post-processed GNSS. We verified the reference
quality independently: on straight survey legs the cross-track scatter is
1.50\,m and the step-length scatter 0.60\,m, so the reference is clean relative
to the errors we report.

Of eleven flights we evaluate ten. The excluded one has no attitude or heading
columns in its metadata, which the method requires; our loader rejects it
explicitly rather than producing unsupported numbers. One flight ships its
basemap as a $2\times2$ grid of GeoTIFFs totalling 4.5\,GB rather than a single
file; we present these to the pipeline through a GDAL virtual raster so that
no copy is made, which is also how tiled basemaps would arrive in deployment. Per-flight ground sampling distance and
camera boresight are estimated from each flight's own first 20\% and all
reported figures come from the remaining 80\%.

We report coverage (fraction of frames for which a position is produced),
median and 90th-percentile error, and matching calls per frame. All experiments
run on a laptop NVIDIA RTX 3050 Ti with 4\,GB of VRAM; peak usage is 1.4\,GB
with LoFTR.

\section{Results}
\label{sec:results}

\begin{figure}[t]
\centering
\includegraphics[width=\columnwidth]{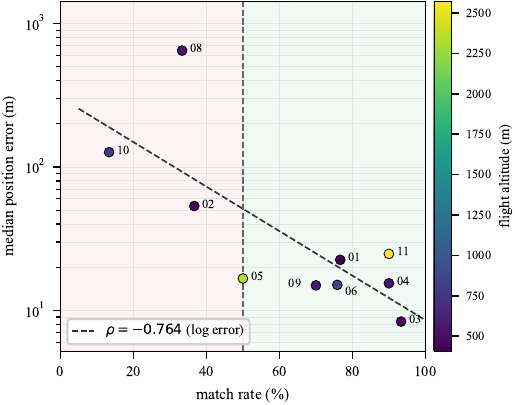}
\caption{Match rate against final accuracy across the ten flights. Match rate
is measured with the true position given, so it describes the data rather than
the algorithm, and it can be evaluated on a planned route before flying.
Colour encodes altitude, which does not separate the groups: the 2572\,m
flight (11) succeeds and the 551\,m flight (08) fails.}
\label{fig:law}
\end{figure}

\begin{table*}[t]
\caption{Per-flight results, fully automatic. The seven flights above the
rule have a match rate of at least 50\%; the three below do not.}
\label{tab:flights}
\centering
\begin{tabular}{lrrrrrrr}
\toprule
Flight & Frames & Altitude (m) & Distance (km) & Match rate & Coverage &
Median error (m) & 90th pct.\ (m) \\
\midrule
03 & 768  & 466  & 74  & 93\% & 100.0\% & \textbf{8.35}  & 20.03 \\
09 & 766  & 546  & 77  & 70\% & 100.0\% & \textbf{14.94} & 59.33 \\
06 & 344  & 834  & 24  & 76\% & 99.7\%  & \textbf{15.06} & 365.32 \\
04 & 738  & 544  & 83  & 90\% & 100.0\% & \textbf{15.44} & 54.64 \\
05 & 473  & 2313 & 30  & 50\% & 99.8\%  & \textbf{16.69} & 182.51 \\
01 & 817  & 406  & 66  & 77\% & 100.0\% & \textbf{22.51} & 114.60 \\
11 & 590  & 2572 & 84  & 90\% & 99.8\%  & \textbf{24.79} & 424.41 \\
\midrule
02 & 1071 & 406  & 86  & 37\% & 99.7\%  & 53.45  & 343.39 \\
10 & 144  & 773  & 9   & 13\% & 84.7\%  & 126.88 & 324.98 \\
08 & 1033 & 551  & 103 & 33\% & 79.7\%  & 648.49 & 3785.02 \\
\bottomrule
\end{tabular}
\end{table*}

Table~\ref{tab:flights} gives per-flight results. Seven flights localise with
median error between 8.4\,m and 24.8\,m and coverage at or above 99.7\%. Three
fail.

\subsection{Component comparison}

Fig.~\ref{fig:trajectory} shows the two failure regimes on the map itself and
Fig.~\ref{fig:cdf} the resulting error distributions.
On flight 03, comparing the three approaches directly: visual odometry alone
covers every frame but drifts to 2803\,m; single-frame map matching achieves
5.46\,m median but only on the 76.6\% of frames it can solve, at 3.80 matching
calls per frame; the fused system covers 100\% of frames at 6.20\,m median with
1.52 calls per frame. The single-frame baseline produces no gross outliers
beyond 100\,m. When retrieval proposes the wrong region, verification rejects
it and the system reports nothing instead of a wrong position.

\subsection{What separates working flights from failing ones}
\label{sec:law}
Performance varies by a factor of 78 across flights, which raises the question
of whether the system fails on some flights or whether some flights are
unmatched\-able. We measure the latter directly: with the true position given,
what fraction of frames match the basemap at all? This is a property of the
data, since no search is involved.

The answer separates the two groups (Fig.~\ref{fig:law}).
Flights with match rate $\geq 50\%$ give
median errors of 8.35--24.79\,m (median 15.44\,m) at coverage $\geq$99.7\%;
those below give 53--648\,m at 80--85\% coverage. The correlation between match
rate and log error is $-0.764$. Altitude is not the discriminator: the 2572\,m
flight works and the 551\,m flight fails.

This matters in practice because measuring the match rate needs no flight:
given a planned route and a basemap, it can be computed in advance.

\subsection{Does the predictor transfer to another sensor?}
\label{sec:night}
The claim behind the match rate is that performance is set by whether camera
and basemap depict a recognisably similar world. Nothing in that is specific
to visible light, so we tested it on a thermal dataset with a different
sensor, terrain and country: Boson-nighttime~\cite{sthn}, 26{,}568 aligned
nighttime thermal/satellite pairs over desert, farmland and roads.

There the daylight pipeline does not degrade gradually; it stops working.
LoFTR on raw thermal returns zero inliers on all 100 frames tested, so it
produces no position at all. Discarding appearance and keeping structure, by
applying CLAHE and a
difference-of-Gaussians band-pass identically to both sides, recovers a
correct fix on 8.6\% of 1000 frames with RoMa.

To see which frames these are, we score each satellite tile for structure
using the basemap alone: Canny edge density minus the fraction of spectral
energy above an eighth of Nyquist, both standardised. The second term is
needed because fine texture such as sand speckle and scrub raises the edge
count without giving a matcher anything to hold. That score separates the frames
that localise from the ones that do not at $\mathrm{AUC}=0.852$, higher than
the inlier count measured \emph{after} matching (0.803). Sorted into deciles,
the least structured tenth of tiles produces no correct fix at all; the most
structured tenth produces 43\%. Used as a pre-filter it also pays for itself
in compute: discarding the lower half of tiles before matching retains 90\% of
the correct fixes.

The predictor therefore holds under a change of sensor, and at night it needs
even less: the basemap alone, with no trial match. It is also useful as a
component. We combine it with a matcher-side check that accepts a fix only
where two band-passed representations agree to within the tolerance, applied
to tiles in the top 30\% by structure. This yields 95\%
precision on 6.2\% of frames while issuing 0.6 matcher calls per frame, against
92\% precision on 2.4\% of frames at 1.0 calls for the tuned single-score gate.

We report this as evidence for the predictor rather than as a night system. A
trustworthy fix on 6\% of frames is still far below what the daylight flights
supply, and the measurements come from a single dataset.

\subsection{Ablation}
Removing components one at a time (300 frames, fixed seed): the boresight
correction is by far the largest single contributor (17.13\,m without it
against 6.62\,m with); removing odometry barely changes the median but
destroys the tail (90th percentile 368\,m against 16\,m), which is exactly
what a motion model is for; removing measurement-driven injection costs
1.0\,m median and 3.3\,m at the 90th percentile.

Two components make no measurable difference. Particle count is nearly
irrelevant (7.08\,m with 100 particles,
6.80\,m with 2000, 6.62\,m with 600), and removing the likelihood outlier floor
changes nothing measurable, because gating and injection already filter bad
fixes upstream.

\subsection{Robustness}
Across twenty conditions on 300 frames, the pattern is that the system is
indifferent to radiometry and sensitive to texture. Fog at maximum severity
costs 0.6\,m; occlusion covering a third of the frame costs 0.6\,m; resolution
loss costs 0.9\,m. Motion blur is the failure mode: moderate blur takes median
error from 6.62\,m to 58.31\,m, and heavy blur to 500\,m. Extreme darkness
prevents initialisation entirely, producing no position at all.

Discarding satellite fixes at random costs little until they become scarce:
6.62\,m at no dropout, 7.38\,m with half of all fixes discarded, 10.76\,m at
75\% and 41.55\,m at 90\%.

Blur can be partially mitigated by equalising the domain: since the basemap
tile is sharp and depicts the same ground at the same scale, the sharpness gap
between query and tile measures the blur, and blurring the tile to match
reduces median error under sustained blur from 44.47\,m to 20.00\,m and the
90th percentile from 214\,m to 91\,m. It does not restore clean performance,
and heavy vibration remains a real limit.

\section{What Makes a Matcher Useful Here}
\label{sec:matcher}

Section~\ref{sec:law} identifies match quality as the binding constraint, which
suggests replacing LoFTR with a stronger matcher. RoMa~\cite{roma} leads
current matching benchmarks. Measured at known true positions it appears to
solve the problem outright: match rate on the three failing flights rises from
12--42\% to 96--100\%, within 2.7\,GB of VRAM.

End-to-end it is far worse: 1669\,m on flight 01, where LoFTR gives 22\,m.

The bake-off asked the wrong question. It showed each matcher only the
\emph{correct} tile, whereas a localization system spends most of its effort
deciding whether a candidate is the right place at all. Matching each frame
against a crop from a random, unrelated part of the map gives:

\begin{center}
\small
\begin{tabular}{lrrr}
\toprule
 & Correct place & Wrong place & Ratio \\
\midrule
LoFTR & 709 inliers & \textbf{0} & 709$\times$ \\
RoMa  & 4598 inliers & 341 & 13.5$\times$ \\
\bottomrule
\end{tabular}
\end{center}

LoFTR returns nothing on unrelated imagery; RoMa returns hundreds of
correspondences. Its apparent advantage was an artifact of a metric that only
measured the easy direction.

Recalibrating the acceptance threshold does not rescue it. Testing raw inlier
count, inlier ratio and matcher confidence on correct-versus-wrong pairs, LoFTR
admits a threshold with zero errors under two of the three criteria; for RoMa
no threshold exists under any criterion, as some wrong places outscore some
correct ones (best accuracy 98.1\%).

End-to-end, with thresholds tuned in RoMa's favour, flight 08 makes the cost
concrete. LoFTR produces a position on 4.5\% of frames, median error 582\,m;
in effect it reports that it does not know. RoMa produces one on 95.5\% of frames
and is 6250\,m wrong on average. In flight the first behaviour triggers a
handover to inertial navigation; the second flies the aircraft six kilometres
off course without indication.

We therefore keep LoFTR, although it is the weaker matcher. This task needs a
property that matching benchmarks do not measure: the willingness to return
nothing.

\section{Limitations}

All ten flights come from one dataset and one country, and although altitudes
span 406--2572\,m and dates 2016--2023, the capture system and basemap class
are common to all. Three of the ten fail, and while the cause is measured, it
is also a real operational limit. Processing is offline at 866\,ms per frame on
a laptop GPU; frames arrive every 7\,s in this data, so it is comfortably
real-time for these flights, but it has not been run on embedded hardware.
Attitude and altitude are assumed available from non-GNSS sensors, and
Section~\ref{sec:selfcal} shows those sensors are themselves imperfect. The
planar homography assumption holds for near-nadir frames and degrades with
obliquity; building relief displacement is the dominant residual error source
and is why the achievable floor is near 6\,m rather than near 1\,m.

The thermal evidence in Section~\ref{sec:night} has a further limitation: it
is entirely per-frame.
That dataset is a grid of aligned tiles from several regions and nights, not a
trajectory, so there is no motion to integrate and the filter was never run on
it. Given that this paper's central claim is that per-frame results
do not predict sequential ones, the night section should be read only as
evidence that the deployability predictor generalises.

\section{Conclusion}

Treating GNSS-denied visual localization as sequential estimation rather than
per-frame retrieval changes which problem is hard. The limiting factor becomes
the many frames that cannot be matched at all, and a motion model covers
exactly those. Across ten real flights the fused
system localises 99.7\% or more of frames at 8--25\,m median wherever the
basemap and the camera depict a recognisably similar world, and the fraction of
frames satisfying that condition can be measured before flight.

The same match geometry that yields position also yields the platform's own
heading error, allowing a magnetometer to be calibrated against the map with no
positioning information. And the matcher study suggests a criterion the
matching literature does not currently report: for localization, selectivity
dominates sensitivity. A matcher that always answers is worse than one that
sometimes declines.

Code, data preparation and every measurement reported here are available at
\url{https://github.com/YusufGUNEL/GeoAnchor}.

\end{document}